\pdfoutput=1
\documentclass[conference]{IEEEtran}
\usepackage{cite}
\usepackage{amsmath}
\usepackage{graphicx}
\usepackage{booktabs}
\usepackage{url}
\usepackage{capt-of}
\usepackage{tikz}
\DeclareRobustCommand{\btn}[1]{\tikz[baseline=(b.base)]\node[draw,circle,inner sep=0pt,minimum size=1.0em,font=\scriptsize\sffamily](b){#1};}
\usepackage{xcolor}
\usepackage{pdfrender}
\definecolor{linkorange}{HTML}{C2541A}
\usepackage[hidelinks]{hyperref}
\begin{document}

\makeatletter
\let\@oldmaketitle\@maketitle
\renewcommand{\@maketitle}{\@oldmaketitle
  \vspace{-0.4em}%
  \begin{center}
    \includegraphics[width=\textwidth]{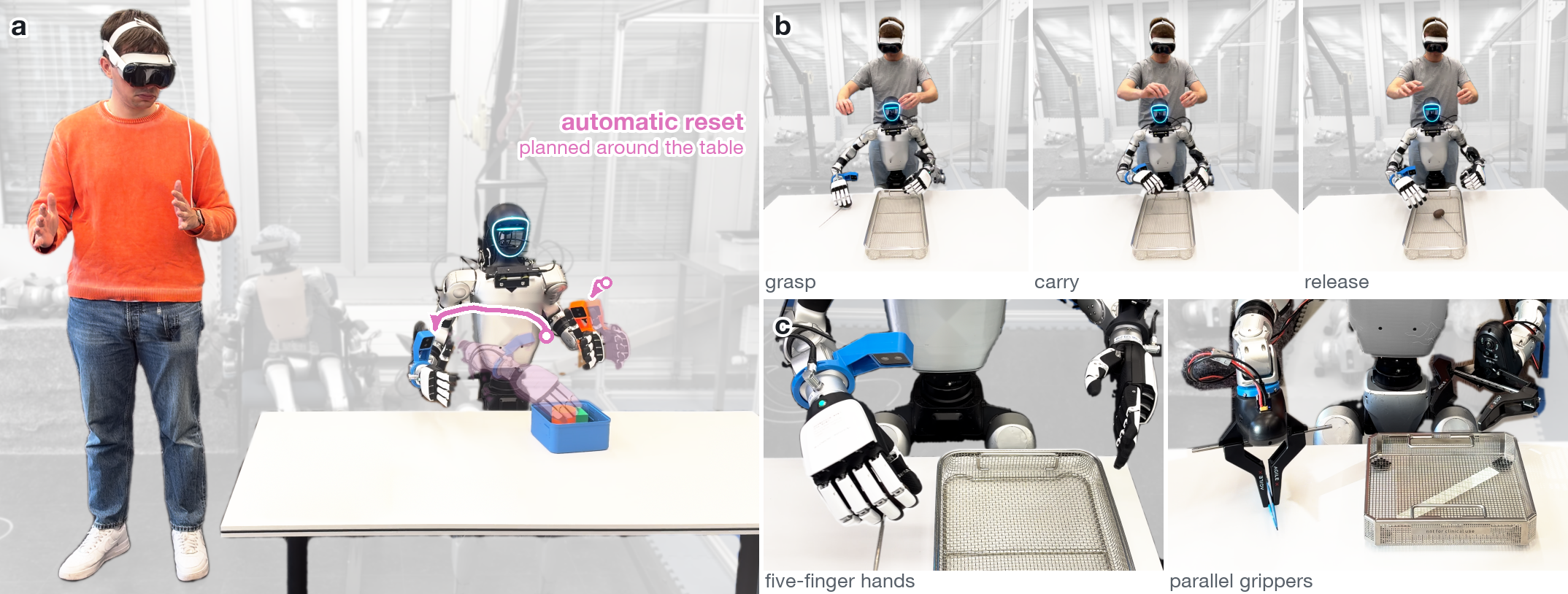}
    \setcounter{figure}{0}%
    \captionof{figure}{\textbf{Single-operator XR data collection on a real humanoid robot.}
    (\textbf{a}) One operator stands beside the robot with a direct view, issues every command from the headset, and triggers a collision-aware reset that returns both arms around the table to a fixed ready pose (arrows) after each episode.
    (\textbf{b}) Grasp, carry, and release during a bimanual demonstration with hand tracking.
    (\textbf{c}) One shared pipeline drives two distinct interfaces and end effectors, five-finger dexterous hands with hand tracking and two-finger parallel grippers with hand controllers, differing only in low-level teleoperation and retargeting.}
    \label{fig:teaser}
  \end{center}
  \vspace{-0.9em}}
\makeatother

\title{SoloXR: Streamlined XR Teleoperation for Humanoid Data Collection}

\author{
    \IEEEauthorblockN{
        Matteo Calabria\textsuperscript{1,*},
        Marvin Lichtsteiner\textsuperscript{2},
        Hao Zhu\textsuperscript{1} and
        Jorge Pe\~na~Queralta\textsuperscript{1}
    }
    \IEEEauthorblockA{
        \textsuperscript{1} Centre for Artificial Intelligence (CAI), ZHAW, Switzerland\\
        \textsuperscript{2} SteelcoBelimed AG, Switzerland\\
        \textsuperscript{*}Corresponding author: \texttt{matteo.calabria@zhaw.ch}\\[0pt]
        \href{https://zhaw-ema.github.io/soloxr-page/}{\color{linkorange}\textpdfrender{TextRenderingMode=FillStroke,LineWidth=0.25pt}{\texttt{https://zhaw-ema.github.io/soloxr-page}}}
    }
}

\maketitle
\setcounter{figure}{1}

\begin{abstract}
Extended reality (XR) headsets offer a reusable interface for teleoperating high-DoF bimanual and humanoid robots, yet turning live teleoperation into scalable real-world data collection remains a workflow bottleneck.
Existing XR setups often need a second operator at a keyboard to start and save episodes and to reset the scene, while the operator wearing the headset must teleoperate the arms back inside every episode, which lengthens episodes and risks collisions with the workspace.
We present SoloXR, an open-source, onboard XR data-collection pipeline that combines headset-native episode commands (controllers and head gestures), direct-view relative wrists, and collision-aware resets to a fixed ready pose, all built as modular components that are robot- and framework-agnostic by design.
Compared against Unitree's own open-source teleoperation system on a bimanual gripper task with the Unitree G1, our pipeline cuts session time per successful episode from 45.7 to 21.5~s with one active operator instead of two (4.3$\times$ less person-time) and reduces onboard storage per successful episode from 295 to 90~MB.
The collision-aware resets avoid the table in all 900 episodes, whereas unchecked moves could hit it.
With only low-level teleoperation and retargeting changed, the same pipeline transfers to five-finger dexterous hands with hand tracking (about 37~s per saved episode), and takes a new gripper task from first demonstration to a trained policy deployed on hardware in less than 3~hours.
\end{abstract}

\begin{IEEEkeywords}
teleoperation, extended reality, humanoid robots, bimanual manipulation, data collection, imitation learning
\end{IEEEkeywords}

\section{Introduction}
\label{sec:introduction}

Consumer XR headsets have become a common interface for teleoperating robots: their built-in head and hand tracking works out of the box, and the same headset can control a wide range of embodiments, from bimanual arm setups to full humanoids~\cite{cheng2025opentelevision,zhao2026xrobotoolkit,nvidia2026gearsonic,ze2026twist2}.
The main alternative, kinematically matched leader devices such as ALOHA and GELLO~\cite{aloha2team2024aloha,wu2024gello} or exoskeletons such as HOMIE~\cite{ben2025homie}, provides direct joint-to-joint correspondence with the robot, but each device is often built for one specific embodiment.
This flexibility makes XR headsets well suited to collecting data for imitation learning, where a single task is typically demonstrated hundreds of times.

Using XR teleoperation for large-scale data collection, however, exposes three practical problems.
First, each episode has to be started, saved, or discarded through an explicit command.
Keyboard-based interfaces delegate these commands to a second operator~\cite{unitree2026xrteleoperate}, while handheld controllers allow a single operator to issue them~\cite{nvidia2026gearsonic,ze2026twist2} but are unavailable under hand tracking.
Second, without an automatic return to a start pose suited to the task, the operator must teleoperate the arms back at the end of every episode, which lengthens episodes, increases onboard storage, and often drives the arms toward near-singular configurations.
Third, manipulation requires operating close to the environment, such as tables and other obstacles, especially for robots with limited arm reach.
Close to these obstacles, unchecked joint moves, for example a straight joint-space move from rest to a working pose, can cause collisions that damage costly and fragile grippers and dexterous hands~\cite{tan2026characterization,shaw2023leap}.

We present SoloXR, a modular data-collection pipeline for humanoid XR teleoperation in which a single operator runs every episode from the headset, including its hand controllers (Fig.~\ref{fig:teaser}).
With hand controllers, episode commands follow bindings consistent with existing humanoid frameworks, so operators can reuse familiar controls; with hand tracking, three head gestures issue the same commands while both hands remain free for the task.
After every saved or discarded episode, a collision-aware reset returns both arms to a fixed ready pose while avoiding the table and the robot's own body, so that every episode starts from the same posture.
A fixed head reference and relative wrist mapping decouple the operator's viewpoint from arm control.
The operator can thus turn to inspect the scene without moving the arms, or pause tracking, reset the scene, and resume from a new position without recalibration, while viewing the real robot directly through pass-through.
SoloXR is built on Unitree's XR-Teleoperate for the Unitree G1 and released open source.
The whole pipeline runs on the robot's onboard computer and transfers from two-finger grippers to five-finger dexterous hands with only the low-level end-effector control changed.

We compare SoloXR with XR-Teleoperate on the same robot, operator, and task, and evaluate it across 900 real-world episodes on two Unitree G1 humanoids with different end effectors, recorded by two operators, one of them with no prior teleoperation experience.
SoloXR halves the staffing per session, from two people to one, and reduces the session time per successful episode from $45.7$ to $21.5$~s; its resets remain collision-free across all 900 episodes.
Our contributions are as follows:
\begin{enumerate}
  \renewcommand{\labelenumi}{\arabic{enumi}.}
  \item We design SoloXR, an open-source, robot- and framework-agnostic data-collection pipeline in which a single operator runs every episode of humanoid XR teleoperation from the headset, for parallel grippers and dexterous hands alike.
  \item We integrate collision-aware resets with headset-native episode commands, including head gestures for hand tracking without physical buttons, protecting fragile end effectors while standardizing episode starts and resetting tracking state.
  \item We evaluate SoloXR on two Unitree G1 humanoids against XR-Teleoperate, including a recording session by an operator with no prior teleoperation experience and policies trained from the collected data.
\end{enumerate}

\section{Related Work}
\label{sec:related-work}

\subsection{Kinematically Matched Leader-Follower Interfaces}
Kinematically matched leader devices are widely adopted for bimanual manipulation because direct joint-to-joint correspondence bypasses inverse kinematics and gives operators immediate, predictable arm control.
ALOHA~\cite{zhao2023learning} and ALOHA~2~\cite{aloha2team2024aloha} pair follower arms with smaller leader arms sharing the same kinematic structure, and Mobile ALOHA extends this leader-follower teleoperation to a wheeled mobile base~\cite{fu2025mobile}.
GELLO lowers the barrier to entry with scaled kinematic replicas for arms such as Franka, UR5, and xArm~\cite{wu2024gello}.
Recent work brings this paradigm to humanoids: HOMIE uses 3D-printed 7-DoF isomorphic exoskeleton arms tailored to the Unitree G1 and Fourier GR-1, mapping seven leader joint readings directly to each arm without IK~\cite{ben2025homie}.
Despite these strengths, every target morphology requires dedicated mechanical leader hardware to fabricate, mount, and maintain.
Consumer XR headsets instead provide a reusable off-the-shelf interface across embodiments, trading robot-specific hardware for software retargeting from sparse spatial poses.

\subsection{XR Interfaces and Kinematic Redundancy}
Consumer XR headsets track the operator's head and hands directly, adding lower-body control via joysticks or two lower-leg trackers~\cite{nvidia2026gearsonic,ze2026twist2,pico2026motion}.
On 7-DoF arms such as those of the Unitree G1, wrist-only tracking leaves one local redundant degree of freedom, allowing elbow drift or abrupt posture switches, while poorly conditioned Jacobians near singularities can amplify small wrist motions into large joint velocities unless damped~\cite{tan2026humanlike,wampler1988applications,jorgensen2024effective}.
Prior systems constrain elbow posture with auxiliary trackers~\cite{zhao2026xrobotoolkit}, secondary posture objectives~\cite{tan2026humanlike,jorgensen2024effective}, or full-body skeletal estimates (e.g., GEAR-SONIC's \texttt{POSE} mode versus its three-point \texttt{VR\_3PT} mode)~\cite{nvidia2026gearsonic,ze2026twist2}.
For viewing and mapping, Open-TeleVision provides stereoscopic camera feedback~\cite{cheng2025opentelevision}, OpenTeach~\cite{iyer2025openteach} and XRoboToolkit~\cite{zhao2026xrobotoolkit} support pass-through or direct observation with pause and relative control, VisionProTeleop streams native Vision Pro tracking~\cite{park2024using}, and GEAR-SONIC recalibrates wrists against the current robot pose upon entering \texttt{VR\_3PT}~\cite{nvidia2026gearsonic}.
Our pipeline pairs a fixed head reference with relative wrists across hand controllers and hand tracking, adds a native Vision Pro pass-through client for direct viewing, and returns arms to a fixed ready pose between episodes.

\subsection{Single-Operator Episode Control}
Operating a humanoid robot safely typically requires a second person standing by to trigger an emergency stop~\cite{nvidia2026gearsonic}.
Moving episode commands off the keyboard, however, lets a single operator run the full teleoperation and recording loop, which keyboard-driven setups such as XR-Teleoperate do not allow~\cite{unitree2026xrteleoperate}.
TWIST2 turns handheld PICO controllers into a single-operator control center and segments long recordings into episodes offline~\cite{ze2026twist2}, whereas GEAR-SONIC binds controller chords to start, save, and flag episodes for discard, with voice feedback during recording~\cite{nvidia2026gearsonic}.
With hand tracking, physical controller buttons disappear: Open-TeleVision reports an ending posture that stops recording~\cite{cheng2025opentelevision}, while ALOHA~2~\cite{aloha2team2024aloha} and dex-teleop~\cite{generaltrajectory2026dexteleop} rely on foot pedals (combined with Quest hand tracking in dex-teleop), which tether a standing operator to one floor location.
Our pipeline shares GEAR-SONIC's controller bindings so operators switch across humanoid frameworks without relearning controls, and introduces three quick head gestures for start, save, discard, and tracking toggles with hand tracking, avoiding both foot pedals and hand-performed episode commands, so the operator can move around the robot with both hands free for the task.

\subsection{Between-Episode Resets and Collision Avoidance}
Repeated demonstrations near a table or other obstacles expose fragile end effectors to collisions, while episodes without a reset between them start from inconsistent poses and carry posture accumulated in one episode into the next.
For structured data collection, HandUMI returns enabled fixed-base arms home after save or discard and lets an operator park an individual arm via a gripper hold~\cite{murobotics2026handumi}, whereas dex-teleop enforces homing prior to each episode~\cite{generaltrajectory2026dexteleop}.
For in-session recovery, GEAR-SONIC provides wrist recalibration and \texttt{POSE}-mode recovery without documenting a return to a fixed start pose~\cite{nvidia2026gearsonic}, while Axol disengages tracking and returns the arms to a configured rest pose after each episode and on a Quest button press, checking self-collisions but leaving table objects out of its collision model~\cite{almond2026axol}.
Our pipeline runs a collision-aware reset on the humanoid after every episode, modeling both the robot body and the table to protect end effectors and standardize episode starts.
Table~\ref{tab:collection-comparison} lists, for the closest frameworks, the interface through which the operator starts, saves, and discards an episode in each input mode, and whether the arms return safely to a start pose between episodes.

\begin{table}[t]
  \centering
  \caption{Episode control (starting, saving, and discarding an episode) in open-source XR teleoperation frameworks, for each input mode. $\bullet$: from the headset; $\circ$: partial; $\times$: mode not offered; n.s.: not stated.}
  \label{tab:collection-comparison}
  \footnotesize
  \setlength{\tabcolsep}{2.6pt}
  \begin{tabular}{@{}lcccc@{}}
    \toprule
    & & \multicolumn{2}{c}{\textbf{Episode control}} & \\
    \cmidrule(lr){3-4}
    \textbf{Framework} & \textbf{Humanoid} & \textbf{Controllers} & \textbf{Hand tracking} & \textbf{Safe reset} \\
    \midrule
    XR-Teleoperate~\cite{unitree2026xrteleoperate} & $\bullet$ & Keyboard & Keyboard & None \\
    GEAR-SONIC~\cite{nvidia2026gearsonic} & $\bullet$ & $\bullet$ & $\times$ & n.s. \\
    TWIST2~\cite{ze2026twist2} & $\bullet$ & $\circ$ & $\times$ & n.s. \\
    Open-TeleVision~\cite{cheng2025opentelevision} & $\bullet$ & $\times$ & $\circ$ & n.s. \\
    dex-teleop~\cite{generaltrajectory2026dexteleop} & $\times$ & $\times$ & $\circ$ & $\circ$ \\
    Axol~\cite{almond2026axol} & $\times$ & $\bullet$ & $\times$ & $\circ$ \\
    \midrule
    \textbf{SoloXR} & $\bullet$ & $\bullet$ & $\bullet$ & $\bullet$ \\
    \bottomrule
  \end{tabular}
\end{table}

\section{System Overview}
\label{sec:system}

\begin{figure*}[t]
  \centering
  \includegraphics[width=\textwidth]{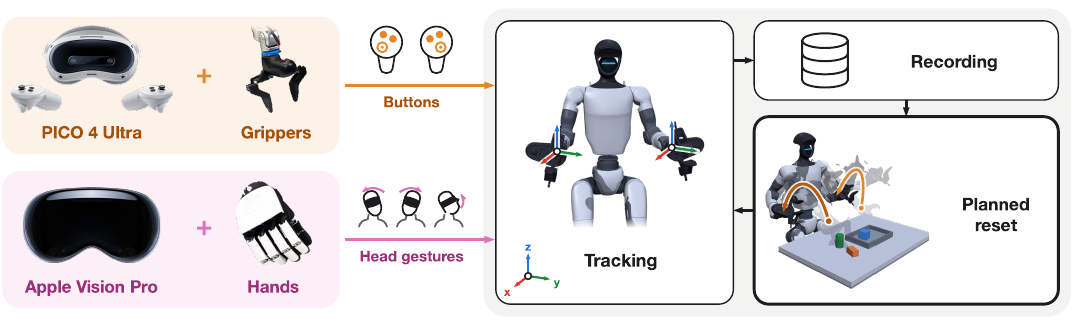}
  \caption{\textbf{One pipeline for different inputs.}
  Hand controllers of a PICO~4 Ultra drive two-finger grippers (orange), and hand tracking on an Apple Vision Pro drives five-finger hands (pink).
  Only the low-level end-effector teleoperation differs.
  Tracking, recording, and the planned reset to the ready pose are shared and run on the robot's onboard computer.}
  \label{fig:system}
\end{figure*}

Fig.~\ref{fig:system} traces one episode through the pipeline.
Enabling tracking anchors a fixed head reference and relative wrists so the operator watches the robot directly (Sec.~\ref{sec:head-reference}, \ref{sec:headset-input}); the same operator starts, saves, or discards episodes from the headset (Sec.~\ref{sec:episode-loop}); an onboard planner resets both arms around the table to a fixed ready pose (Sec.~\ref{sec:resets}); and all processes run together on the onboard computer (Sec.~\ref{sec:recording}).

\subsection{Platform and Software Foundation}
\label{sec:platform}

We deploy the pipeline on two 29-DoF Unitree G1 humanoids where lower-body balance and upper-body manipulation are decoupled, and our pipeline controls the upper body (the 14 arm joints and end effectors).
The gripper robot is equipped with Pika parallel grippers with built-in wrist cameras and a ZED~X head camera, teleoperated via a PICO~4 Ultra with hand controllers.
The hand robot is equipped with two Inspire RH56DFTP five-finger hands (6 DoF, 12 joints each), a ZED~Mini head camera, and two RealSense D405 wrist cameras, teleoperated via an Apple Vision Pro with hand tracking.
The pipeline runs on each robot's onboard computer, a Jetson Orin NX, and the headset connects to it over Wi-Fi.

Between the two embodiments, only the low-level end-effector teleoperation and retargeting differ; the episode loop, reference framing, collision-aware reset planner, and onboard recorder are shared unchanged.
With grippers, a controller trigger sets the opening width directly, whereas with five-finger hands, retargeting maps the operator's tracked finger positions to the hand's joint angles.
Our pipeline builds on Unitree's XR-Teleoperate~\cite{unitree2026xrteleoperate}, keeping its image streaming, WebXR transport, and stock arm IK solver.
A lightweight bridge exposes Pika grippers through Unitree's gripper interface.
For Inspire hands, we retain the DexPilot objective~\cite{handa2020dexpilot} of dex-retargeting~\cite{qin2023anyteleop} in a NumPy backend that gives $3.2\times$ faster retargeting with identical actuator commands, running the hand control loop at about $94$~Hz on the onboard computer.

\subsection{Single-Operator Episode Loop}
\label{sec:episode-loop}

Unlike XR-Teleoperate, which takes episode commands from the keyboard and offers no discard command, our pipeline issues every episode command from the headset, through its controllers or through head gestures (Table~\ref{tab:commands}).
With hand controllers, we reuse GEAR-SONIC's controller bindings~\cite{nvidia2026gearsonic} so operators can switch between humanoid frameworks without relearning bindings; tapping \btn{A} alone saves an active episode (or between episodes turns tracking off) and triggers a reset to the ready pose, rather than exiting as in stock XR-Teleoperate.
With hand tracking, both hands are occupied, so we detect three quick head gestures from the headset pose.
A right tilt starts or saves an episode, a left tilt discards an active episode (or between episodes turns tracking off and triggers a reset), and a look-up toggles tracking.
Slower head motion during the task triggers no command, and the fixed head reference keeps gestures from moving the arms.
In practice, head gestures started and ended all 599 episodes recorded with hand tracking (1.6 saved episodes per minute, Sec.~\ref{sec:hands-transfer}).
Head gestures are ignored while a planned move executes, whereas controller inputs can take over; with hand tracking, a session starts and exits via keyboard (\texttt{q}, or Ctrl+C).

\begin{table}[t]
  \centering
  \caption{Headset commands during an episode with hand controllers and with hand tracking; between episodes, save starts an episode and discard (or tap~\btn{A}) resets to the ready pose.}
  \label{tab:commands}
  \footnotesize
  \setlength{\tabcolsep}{3pt}
  \begin{tabular*}{\columnwidth}{@{\extracolsep{\fill}}lll@{}}
    \toprule
    \textbf{Action} & \textbf{Hand controllers} & \textbf{Head gestures} \\
    \midrule
    Start / quit session & \btn{A}+\btn{B}+\btn{X}+\btn{Y} & Keyboard (\texttt{q}) \\
    Emergency damping & Click both sticks & Ctrl+C (twice) \\
    Toggle tracking & Tap left stick & Look up \\
    Start / save + reset & Left grip + \btn{A} (or tap \btn{A}) & Right tilt \\
    Discard + reset & Left grip + \btn{B} & Left tilt \\
    \bottomrule
  \end{tabular*}
\end{table}

The robot speaks short status cues through its built-in speaker using LeRobot's phrases~\cite{cadene2024lerobot} to confirm recording start, discard, and recorder readiness, so the operator gets confirmation without looking away from the robot (controller tracking toggles remain silent), and moves discarded episodes to a separate folder for review without polluting datasets.
Standing beside the robot, the same operator also resets the scene between episodes, placing the objects for the next one, so the entire teleoperation and recording loop is run by one operator.
A second person still stands by as a safety observer with an emergency stop but takes no part in the loop, so one observer could in principle supervise several robots, whereas keyboard-based setups need a second active operator at every robot.

\subsection{Fixed Head Reference and Relative Wrists}
\label{sec:head-reference}

XR-Teleoperate couples wrist targets to live head yaw and maps hand poses in an absolute reference frame, so turning the head moves the arms and enabling tracking jumps toward the hands unless the operator pre-aligns manually.
When the operator enables tracking at $t_0$, our pipeline freezes the operator's head pose as a fixed head reference for all subsequent hand poses and stores, per arm, the hand pose $(R_h^0, p_h^0)$ and commanded robot end-effector pose $(R_e^0, p_e^0)$.
Subsequent hand poses $(R_h, p_h)$ map to wrist targets as
\begin{align}
  R_e &= R_e^0 \, (R_h^0)^{\top} R_h, \label{eq:relative-rotation}\\
  p_e &= p_e^0 + p_h - p_h^0. \label{eq:relative-position}
\end{align}
At $t_0$, $(R_e, p_e) = (R_e^0, p_e^0)$, eliminating startup jumps, as in GEAR-SONIC~\cite{nvidia2026gearsonic}.
The fixed head reference decouples viewing from control: the operator can look around the scene while the arms stay still.
Re-capturing the head reference on every deliberate engagement lets the operator turn or step aside to reset the scene without recalibrating.
In offline checks, every deliberate gesture was detected with no false trigger in 90~s of task head motion, the arms stayed still during a $40^\circ$ head turn and a $2$~s hand-tracking dropout, and the wrists re-anchored without a jump.

\subsection{Native Pass-Through Headset Input}
\label{sec:headset-input}

On the Apple Vision Pro, XR-Teleoperate's browser-based WebXR interface shows only a head-locked camera view and receives about $20$ wrist poses per second.
We instead stream head and hand poses natively through Tracking Streamer, the open-source visionOS app of VisionProTeleop~\cite{park2024using}, which keeps the room visible in pass-through at about $67$ wrist poses per second while converting into WebXR conventions so the rest of the pipeline stays unchanged.
The higher rate shortens the interval between consecutive wrist targets from about $50$ to $15$~ms.
Pass-through also shows the robot, the objects, and the surrounding scene directly, with natural depth and a full field of view, which a head-locked camera view provides only in part while the operator stands beside the robot and resets the scene.

\subsection{Collision-Aware Resets}
\label{sec:resets}

XR-Teleoperate has no return between episodes, so each episode starts wherever the operator left the arms.
At startup, it drives the arms from rest straight to its default pose at up to $30$~rad/s, potentially colliding with objects or furniture around the robot; in our setup, this move passes through the table edge.
Our pipeline defines one fixed ready pose per end effector and executes an automatic collision-aware reset whenever an episode is saved or discarded from the headset, or when the operator triggers one between episodes (Table~\ref{tab:commands}).
On the hand robot, each reset first opens both Inspire hands (Pika grippers retain their last target) and then invokes an onboard planner to route both arms to the fixed ready pose.
Returning to the fixed ready pose ensures that each episode starts from the same arm posture, which also gives policy learning a consistent initial state.

The planner checks every reset against the table and the robot's body, plans in about $120$~ms on the onboard computer, and executes trajectories at $1$~rad/s.
The table model is defined once per workspace and then reused for every reset.
Quitting the session triggers a planned move to the robot's resting pose, with the arms lowered at its sides, before the motors are released; a second interrupt releases immediately as an emergency stop, and clicking both controller sticks damps all motors.
Policy deployment reuses the identical planned moves before and after every rollout.
During live teleoperation, collision avoidance is left to the operator; Sec.~\ref{sec:safety} evaluates the automatic moves.

\subsection{Onboard Deployment and Portability}
\label{sec:recording}

Camera servers, end-effector drivers, teleoperation, IK, hand retargeting, reset planning, and recording all run together on the onboard computer, leaving the Wi-Fi headset as the only external device.
The recorder timestamps every image and state sample at $\approx 30$~Hz, stores camera JPEGs directly as received rather than decoding and re-encoding them, refuses to start if any camera image is missing, and logs joint states and finger forces at full stream rates.
Linearly interpolating arm joint targets between operator samples smooths the jumps between 30~Hz updates that otherwise cause visible shaking.
Beyond this deployment, none of these components depends on XR-Teleoperate: relative wrists need only a head pose and two wrist poses, episode commands read buttons or head pose, and the planner needs only arm joint angles and a model of the static obstacles, here a table.
The same pipeline already runs on two G1 robots with two end effectors and two headsets, for both teleoperation and policy deployment.

\section{Experiments}
\label{sec:experiments}

We evaluate the proposed teleoperation pipeline on the two G1 robots using bimanual recording sessions collected for policy training: picking tweezers from a table into a basket (and the reverse) with grippers, and picking a chisel into a basket with five-finger hands.
In both setups, both arms are actively teleoperated: one arm manipulates the object while the second arm actively positions its wrist camera to provide an additional viewpoint.
Thirteen recording sessions at a table comprise 900 episodes (742 saved, 158 discarded).
The experiments address three questions:
\textbf{Q1:} How much faster is collection with our pipeline than with stock XR-Teleoperate on the gripper robot, and how do episode length, storage, and arm posture change?
\textbf{Q2:} Do collision-aware resets avoid the table and standardize episode starts?
\textbf{Q3:} Does the same pipeline transfer to five-finger dexterous hands with hand tracking, and how long does it take from the first recorded episode to a working policy?

\begin{figure*}[t]
  \centering
  \includegraphics[width=\textwidth]{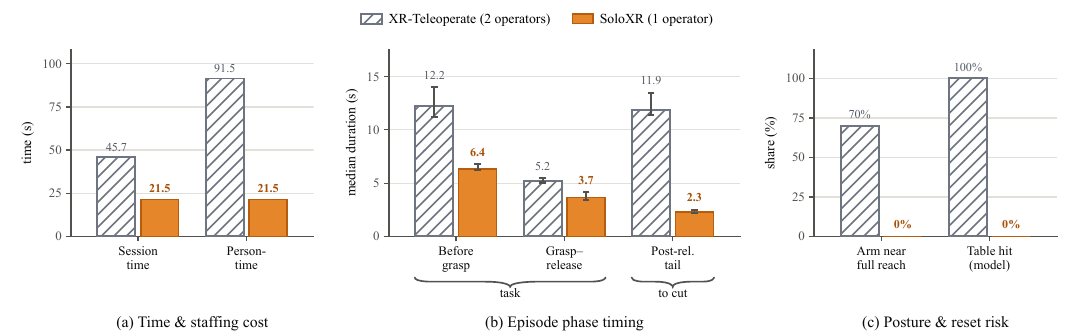}
  \caption{Comparison against stock XR-Teleoperate on the same gripper robot, operator, and task (11 episodes each). (a)~Session time and person-time per successful episode. (b)~Median duration of each episode phase (error bars: interquartile range). (c)~Share of task frames with the right arm above 95\% of its reach, and share of moves from the resting pose that pass through the table (planner's model).}
  \label{fig:results}
\end{figure*}

\subsection{Comparison Against Stock XR-Teleoperate}
\label{sec:stock-comparison}

To quantify the effect of our pipeline on the gripper robot, we compare it against Unitree's XR-Teleoperate using the same robot, operator, and tweezers-into-basket task.
One change was required to run the baseline safely at the table: its arms started and exited at the robot's resting pose rather than the default pose, because at the default pose the grippers touched the table.
Table~\ref{tab:stock} compares the stock recording session (11 episodes in 7.6~min, 10 successful) against the first 11 episodes of the first gripper recording session with our pipeline (all successful), so that practice gained in later episodes cannot favor our pipeline.
Over all 105 episodes of that session, our values stay close, at $21.0$~s and $92$~MB per successful episode with 100 of 105 successful.

\begin{table}[t]
  \centering
  \caption{Comparison against stock XR-Teleoperate on the same gripper robot, operator, and task (11 episodes each). Times and storage are session totals divided by successful episodes. Near full reach: share of task frames with the right arm above 95\% of its reach. A safety observer is present in both cases and is not counted.}
  \label{tab:stock}
  \footnotesize
  \setlength{\tabcolsep}{3pt}
  \begin{tabular*}{\columnwidth}{@{\extracolsep{\fill}}lccc@{}}
    \toprule
    \textbf{Measure} & \textbf{XR-Teleoperate} & \textbf{SoloXR} & \textbf{Gain} \\
    \midrule
    \multicolumn{4}{@{}l}{\textit{Time \& staffing}} \\
    Operators $\downarrow$ & 2 & \textbf{1} & $2.0\times$ \\
    Session time (s) $\downarrow$ & 45.7 & \textbf{21.5} & $2.1\times$ \\
    Person-time (s) $\downarrow$ & 91.5 & \textbf{21.5} & $4.3\times$ \\
    \midrule
    \multicolumn{4}{@{}l}{\textit{Recording, curation \& posture}} \\
    Post-release tail, med.\ (s) $\downarrow$ & 11.9 & \textbf{2.3} & $5.2\times$ \\
    Onboard storage (MB) $\downarrow$ & 295 & \textbf{90} & $3.3\times$ \\
    Failed episodes & Not marked & \textbf{Flagged} & --- \\
    Right arm near full reach (\%) $\downarrow$ & 70.2 & \textbf{0.0} & $-70.2$\,pp \\
    \bottomrule
  \end{tabular*}
\end{table}

Because XR-Teleoperate starts and saves episodes only from the keyboard, a second operator used the keyboard and reset the scene while the first controlled the robot; our pipeline runs the entire loop with one operator, $2.1\times$ faster and with $4.3\times$ less person-time per successful episode (Fig.~\ref{fig:results}a).
Most of the time saved lies before the grasp and after the release (Fig.~\ref{fig:results}b; both $p=0.0001$, Mann-Whitney), not in faster arm motion: gripper speed did not differ significantly ($p=0.053$), and neither did success rate ($p=0.46$, Fisher).
Without a reset, the stock operator must teleoperate both arms back inside every episode, which leaves a tail after task completion to cut before training and makes stock episodes $2.6\times$ longer.
Longer episodes and re-encoded camera images make stock use $295$~MB per successful episode versus $90$~MB in ours, so 100~GB holds about 340 stock episodes but 1{,}100 of ours; failed stock episodes also stay on disk unmarked, whereas ours are flagged on the spot and moved to a separate folder.

Because the robot stands close to the table, its resting grippers sit below the overhanging tabletop.
XR-Teleoperate has no automatic move that brings the arms over the table edge, and its grippers follow the operator's hands directly (absolute wrist mapping, Sec.~\ref{sec:head-reference}).
Getting the grippers above the table therefore mostly requires extended arm configurations: the right arm is near full reach (above $95\%$ of its reach) in $70.2\%$ of task frames, versus $0.0\%$ in ours, where the planner routes both arms around the table edge to a ready pose above the table with the elbows bent (Fig.~\ref{fig:results}c).
Near full reach, the wrist cannot follow the operator's hand any further outward, and the arm approaches a singularity, where the IK must trade tracking error against large or abrupt joint motion~\cite{wampler1988applications,jorgensen2024effective}.

Given these results, and since stock XR-Teleoperate had already brought the grippers into contact with the table, we did not repeat the comparison on the hand robot, whose five-finger hands are more fragile than parallel grippers.

\subsection{Tabletop Reset Safety and Start Repeatability}
\label{sec:safety}

\begin{figure*}[t]
  \centering
  \includegraphics[width=\textwidth]{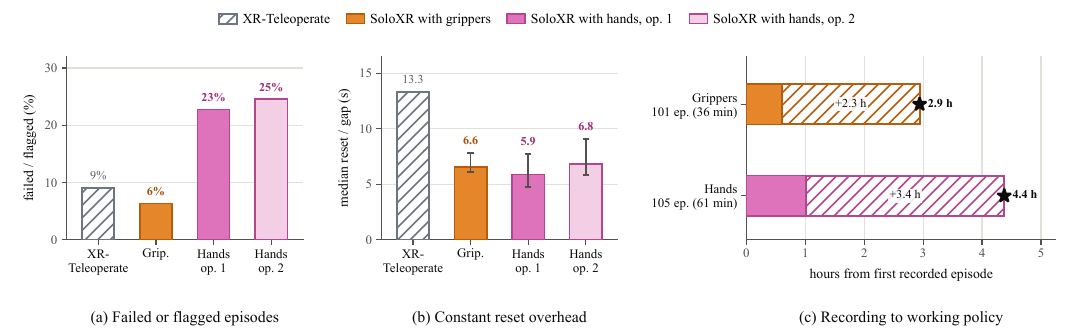}
  \caption{Transfer to five-finger hands and time to a working policy. (a)~Share of episodes that fail (XR-Teleoperate) or are flagged by the operator (SoloXR). (b)~Median time between episodes (error bars: interquartile range). (c)~Hours from the first recorded episode to the first successful rollout (solid: recording; hatched: conversion, training, and deployment).}
  \label{fig:transfer}
\end{figure*}

Tabletop manipulation with the G1 is constrained by its limited arm reach (about $0.38$~m from shoulder to wrist when fully extended): to reach objects on the table, the robot must stand close to it, here $5$~cm from a $0.72$~m table.
In this configuration, the tabletop is higher than the resting hands and overhangs them, while every working pose is above it.
Every straight joint-space move between the resting pose and a working pose therefore passes through the tabletop: in the planner's collision model, this holds for every working pose sampled from the 900 episodes, even allowing for the model's largest measured error (Fig.~\ref{fig:results}c).
On every launch, stock XR-Teleoperate moves the arms straight in joint space from rest to the default pose, through the table edge, and on every exit it releases the arms unsupported above the tabletop.
Even from the default pose above the table, the straight move that follows tracking activation would enter the table in $10\%$ of the episodes.
By contrast, our planner found collision-free routes to the ready pose from the final arm configuration of all 900 episodes, at $1$~rad/s instead of up to $30$~rad/s (Fig.~\ref{fig:results}c).
These checks evaluate commanded paths in a static model; on the real robots, no gripper or five-finger hand was damaged across all 900 episodes.

Automatic resets also start all 742 saved episodes within $1.8^\circ$ of the ready pose, and the arms begin moving in under $0.2$~s (median).
Across all 900 episodes, the IK produced no abrupt configuration change (no joint step of $10^\circ$ or more between consecutive commands), although the elbow drifted slowly during long holds at a fixed wrist pose; each reset to the ready pose, which also clears the IK filter, removes this drift before the next episode.

\subsection{Transfer to Dexterous Hands and Downstream Policies}
\label{sec:hands-transfer}

Swapping only low-level teleoperation and hand retargeting extends the pipeline to five-finger dexterous hands with hand tracking.
Across all recording sessions, a single operator saves $2.6$ episodes per minute of recording with grippers and $1.6$ with five-finger hands, including every reset and discarded episode.
With five-finger hands, objects slip or fall more often than with parallel grippers, so operators flag more episodes ($23\%$ for Operator~1 and $25\%$ for Operator~2 against $6\%$ with grippers, compared with $9\%$ unflagged failures in stock, Fig.~\ref{fig:transfer}a); flagging a failed episode on the spot via head gesture together with the automatic reset keeps dataset curation fast without post-hoc video filtering, while automatic truncation at the last arm pause removes a median $0.62$~s ($4.4\%$ of samples) of save-tilt tail motion.
Between episodes, the collision-aware reset costs about $6$~s across both end effectors and both operators (medians $6.6$~s with grippers, $5.9$~s for Operator~1 with hands, and $6.8$~s for Operator~2), against a $13.3$~s gap between episodes with the stock program (Fig.~\ref{fig:transfer}b).
Operator~2, with no prior teleoperation experience, started directly on the five-finger hands and saved 101 episodes in a first recording session at $1.28$ episodes/min versus $1.73$ for Operator~1 on the same day; although novice episodes lasted longer ($25.6$ vs.\ $14.9$~s median), the reset overhead stayed nearly constant ($6.8$ vs.\ $5.7$~s on that day).

Episodes recorded with both end effectors train working hardware policies within one afternoon (Fig.~\ref{fig:transfer}c).
On the gripper robot, 101 episodes ($36$~min) yielded a first successful ACT~\cite{zhao2023learning} rollout $2.3$~hours after recording ended ($2.9$~hours from the first recorded episode).
On the hand robot, 105 chisel episodes by Operator~1 ($61$~min) yielded a first successful ACT rollout $3.4$~hours after recording ended ($4.4$~hours from the first recorded episode).
In scored rollouts of policies trained on that 105-episode hand recording session, baseline ACT succeeded in 8 of 11 rollouts ($73\%$) and a variant that also receives the finger forces in 8 of 13 ($62\%$).
Unlike baseline ACT, which never retried, the force-conditioned variant retried missed grasps, since the finger forces show when a grasp has failed.
Beyond retrying, the same policy kept repeating pick-and-place when the operator put the chisel back on the table, until the rollout's time limit stopped it; this looping emerged on its own, since each demonstration contained a single pick-and-place.
To check that the collected data does not depend on one processing choice or policy architecture, we trained ACT on four differently processed versions of a separate 100-episode gripper recording session, and SmolVLA~\cite{shukor2025smolvla} on the same session; each policy succeeded in every scored rollout, with the object at placements seen in the demonstrations.
Reusing the collision-aware planner during policy deployment also enabled unattended rollout loops: alternating forward and reverse gripper policies ran 319 rollouts over three days, including 53 consecutive rollouts (49 ending on automatic release) without manual arm intervention.

\section{Limitations and Future Work}
\label{sec:limitations}

First, collision avoidance covers only the automatic moves: during live teleoperation, nothing stops the operator from driving an end effector into the table.
The planner also models only the robot body and a fixed tabletop, and does not perceive dynamic objects or people.
Real-time collision avoidance during teleoperation, for example with a GPU planner such as cuRobo~\cite{sundaralingam2023curobo} on depth-based obstacle maps, would close both gaps at a higher onboard compute cost.

Second, the evaluation has a limited scope.
The stock comparison covers 10 successful episodes from one operator on one gripper task; repeating it with more operators and tasks would show how far the gains extend.
The safety audit checks commanded paths in a static model and does not measure contact forces on the real robot.
Collection rates come from only two operators, and we did not measure the latency from the operator's hand motion to the robot's wrist.
We also did not run a formal user study: the operator's experience shows only through collection rates and the first recording session of one novice.
A study with more operators and standard workload and usability questionnaires would measure how the headset interface affects them.

Third, the operator watches the robot directly through pass-through rather than through the robot's cameras.
Direct viewing keeps the operator's wide field of view and natural depth perception and avoids video latency, which matters when working close to the table; a camera stream narrows the view and delays it.
Teleoperating through the robot's cameras has one advantage for policy learning, however: the operator sees what the policy will see, so if the operator can solve a task from the camera views, a policy can likely learn it from the same views.
We evaluated only direct viewing, and comparing both modes for data quality and policy success remains future work.

Finally, we ran the pipeline only on the Unitree G1; porting its modular components to other humanoids and into a whole-body framework such as GEAR-SONIC remains future work.

\section{Conclusion}
\label{sec:conclusion}

Collecting tabletop demonstrations on a humanoid exposes concrete flaws in standard XR teleoperation: keyboard controls needing a second operator, teleoperated arm returns that lengthen episodes and fill onboard storage, arms driven near full reach, and unchecked joint moves that threaten fragile end effectors.
We presented SoloXR, an open-source, onboard XR pipeline that addresses these bottlenecks with headset-native episode commands, direct-view relative wrists, and collision-aware resets to a fixed ready pose.
On the gripper robot against stock XR-Teleoperate, the pipeline halved active staffing and cut session time per successful episode from $45.7$ to $21.5$~s ($4.3\times$ less person-time).
It also shortened the unused recording after each task by $5.2\times$, reduced onboard storage from $295$ to $90$~MB per successful episode, kept the arm away from full reach ($0.0\%$ vs.\ $70.2\%$ of frames), and avoided the table in all 900 planned resets.
With only low-level teleoperation and retargeting changed, the same pipeline carried over to five-finger dexterous hands with hand tracking, completing 900 real-world episodes without damage to a gripper or a hand and training working hardware policies $2.3$ to $3.4$~hours after collection ($2.9$ to $4.4$~hours from the first episode).
Keeping every episode command in the headset and the real robot in direct view turns XR teleoperation into a self-contained tool for single-operator data collection.

\section*{Acknowledgment}
This work was conducted as part of ``Humanoid Robots for Cleaning and Sterilization of Medical Equipment'' (project no.~134.504 IP-ICT), an innovation project supported by Innosuisse.

\bibliographystyle{IEEEtran}
\bibliography{references}

\end{document}